\pdfoutput=1
\documentclass{article}
\usepackage{iclr2027_conference,times}
\usepackage[T1]{fontenc}

\usepackage{amsmath,amsfonts,bm}

\def\eqref#1{equation~\ref{#1}}

\def\1{\bm{1}}

\def\eps{{\epsilon}}

\def\va{{\bm{a}}}

\def\ve{{\bm{e}}}

\def\vh{{\bm{h}}}

\def\vk{{\bm{k}}}

\def\vv{{\bm{v}}}
\def\vw{{\bm{w}}}

\def\mK{{\bm{K}}}

\def\mV{{\bm{V}}}
\def\mW{{\bm{W}}}

\DeclareMathAlphabet{\mathsfit}{\encodingdefault}{\sfdefault}{m}{sl}
\SetMathAlphabet{\mathsfit}{bold}{\encodingdefault}{\sfdefault}{bx}{n}

\usepackage{hyperref}
\usepackage{url}
\usepackage{graphicx}
\usepackage{booktabs}
\usepackage{multirow}
\usepackage{amsmath,amssymb}
\usepackage{xcolor}
\usepackage{colortbl}
\usepackage{array}
\usepackage{tabularx}
\usepackage{makecell}
\usepackage{pifont}
\usepackage{subcaption}
\usepackage{placeins}
\usepackage{wrapfig}
\usepackage{floatrow}
\definecolor{ourdeep}{HTML}{1F5C99}
\definecolor{ourrow}{HTML}{EAF2FB}
\hypersetup{colorlinks=true,citecolor=ourdeep,linkcolor=ourdeep,urlcolor=ourdeep}
\newcommand{\ours}{\rowcolor{ourrow}}
\newcommand{\cmark}{\textcolor{ourdeep}{\ding{51}}}
\newcommand{\xmark}{\textcolor{black!35}{\ding{55}}}
\newcommand{\hd}[1]{\multicolumn{1}{c}{\textbf{#1}}}

\newcommand{\tightrules}{%
  \setlength{\aboverulesep}{0pt}\setlength{\belowrulesep}{0pt}%
  \setlength{\extrarowheight}{1.4pt}}

\newcolumntype{C}[1]{>{\centering\arraybackslash}p{#1}}
\newcolumntype{Y}{>{\centering\arraybackslash}X}

\graphicspath{{figures/}}

\newcommand{\manta}{MANTA}
\newcommand{\best}[1]{\textbf{#1}}

\title{MANTA: Information-Adaptive Context \\ Compression via Matryoshka Tokens and \\ Tolerance-Conditioned Allocation}

\author{%
Jianhan Liao$^{1,2*}$ \quad
Fanhu Zeng$^{3*}$ \quad
Yu Bao$^{1,4}$ \quad
Yikang Li$^{1\dagger}$ \\
\normalfont $^1$Shanghai Innovation Institute \quad $^2$Fudan University \\
\normalfont $^3$Imperial College London \quad $^4$Harbin Institute of Technology
}

\iclrfinalcopy 

\begin{document}
\raggedbottom

\maketitle
\begingroup
\renewcommand{\thefootnote}{\fnsymbol{footnote}}
\footnotetext[1]{Equal contribution.}
\footnotetext[2]{Corresponding author. Email: \texttt{lyk@sii.edu.cn}.}
\endgroup

\begin{abstract}
Context compression enables large language models to process long inputs more efficiently by encoding the original context into compact, reusable representations. However, most existing methods fix a single compression ratio at training time, while a few support several predefined ratios. Either way, every context of a given length receives the same allocation, regardless of its information content, resulting in inefficient resource utilization. To address this, we introduce \emph{information-adaptive context compression}: the allocation grows for information-dense contexts and shrinks for redundant ones. We formalize this through a criterion we call the \emph{minimal sufficient allocation}: the smallest allocation whose excess loss, measured against the full allocation, remains below a global tolerance. We realize this criterion in \manta{}, which exposes the compression ratio as a continuous inference-time condition, built from two components: (1) Matryoshka tokens, a compact nested representation of each chunk with valid arbitrary-length prefixes; (2) a lightweight Elastic Allocator, conditioned on the tolerance, that decides how many Matryoshka tokens each chunk retains from the excess loss its content would incur. \manta{} consistently outperforms existing context compression methods across different compression ratios, improving average token-F1 by 9.3\% relative in domain and 5.4\% out of domain over the strongest compression-matched baseline. Further analyses attribute the improvements to information-adaptive compression, where the allocator flexibly distributes Matryoshka tokens based on context content. The code is publicly available at \url{https://github.com/SII-ljh/MANTA}.
\end{abstract}

\section{Introduction}
\label{sec:intro}

Large language models increasingly leverage rich contextual information~\citep{brown2020gpt3,grattafiori2024llama3}, and are expected to operate over long contexts such as documents retrieved to ground answers in external knowledge~\citep{lewis2020rag,karpukhin2020dpr}, accumulated dialogue histories~\citep{xu2022goldfish,maharana2024locomo}, and entire codebases~\citep{zhang2023repocoder,liu2024repobench}. Such length dominates inference cost, where attention and the key--value (KV) cache grow with the number of tokens, and strains a model's use of mid-context evidence~\citep{liu2024lostmiddle}. Context compression addresses this by re-encoding a long context into a compact compressed representation that replaces the original tokens inside the model. The representation is computed once and reused across queries over the same context, cutting computation and memory while preserving strong downstream performance~\citep{mu2023gist,chevalier2023autocompressors,ge2024icae,li2024500x,liu2026sac}.

\begin{figure}[t]
\vspace{5pt}
\centering
\includegraphics[width=\linewidth]{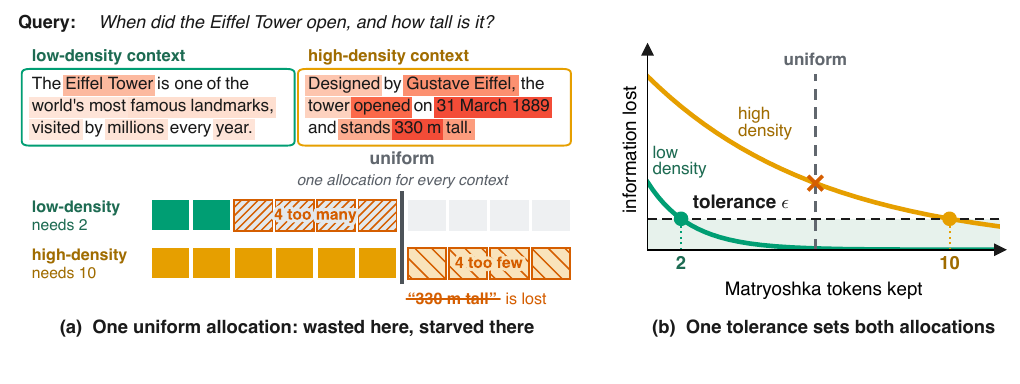}
\caption{Uniform vs.\ information-adaptive context compression. (a) A uniform allocation over-provisions sparse contexts and starves dense ones, dropping a queried fact; \manta{} gives each what its content requires. (b) One tolerance, met at each context's own minimal sufficient allocation.}
\label{fig:motivation}
\vspace{0pt}
\end{figure}

The governing question in context compression is how small a compressed representation can be while still equipping the model with the ability to answer correctly. In practical scenarios, the answer largely varies with the information content of the text: a context introducing several new entities needs a far larger allocation than one carrying little new information, as is shown in Fig.~\ref{fig:motivation}(a). However, existing context compressors largely ignore this heterogeneity, committing to one allocation at training time and applying it uniformly whatever a context contains~\citep{ge2024icae,li2024500x,zhao2025epl,liu2026sac}. This has two drawbacks: (1) a uniform compression ratio over-provisions redundant contexts and starves dense ones, sacrificing accuracy at any average compression ratio; and (2) the ratio is baked into the weights in advance, so every new ratio means training and storing another model. Training with several compression ratios lets one model serve multiple predefined allocations~\citep{zhang2025beacon}, but the served ratio is still specified externally rather than derived from the content.

To handle the problem, we therefore introduce \emph{information-adaptive context compression}: what a context keeps is determined by its own content, and its compression level is continuously controlled at inference time rather than fixed during training. To make this precise, we propose the criterion of \emph{minimal sufficient allocation}: each context keeps the smallest allocation whose excess loss, against its own full allocation, stays below one global tolerance. The tolerance is a single distortion constraint shared by all contexts, so one scalar induces different compression ratios for distinct contents, and the average ratio emerges from the context instead of being imposed on it (Fig.~\ref{fig:motivation}(b)). We realize the principle by proposing \manta{}, \textbf{MA}tryoshka \textbf{N}esting with \textbf{T}olerance-conditioned \textbf{A}llocation, which is built from two components. (1) We apply prefix nesting~\citep{kusupati2022matryoshka} to construct the \emph{Matryoshka tokens} in place of a chunk, where any prefix length forms a valid compressed representation, so one model spans all compression ratios. (2) The Elastic Allocator, a lightweight head conditioned on the tolerance, then decides the allocation of each context based on the excess loss, moving along the nested representation to vary the compression ratio without retraining.

We conduct comprehensive experiments to show that a single \manta{} model outperforms dedicated per-ratio baselines across a wide range of compression ratios, both in and out of domain, improving average token-F1 by 9.3\% relative in domain and 5.4\% out of domain over the strongest baseline; the gains extend to contexts far longer than those seen during training and hold across different model scales and backbone families. Analyses further attribute them to adaptive allocation corresponding to information in the content.
Our contributions are summarized as follows:
\begin{itemize}
\item Unlike existing methods that fix uniform allocation during training, we formulate \emph{information-adaptive context compression}, where allocation follows each context's content and the compression ratio becomes a continuous inference-time condition.
\item We introduce \emph{minimal sufficient allocation} and propose \manta{}: Matryoshka tokens, where any prefix length forms a valid compressed representation, and a tolerance-conditioned Elastic Allocator that reads a chunk's allocation off its content.
\item Extensive experiments show that a single \manta{} model consistently outperforms per-ratio baselines at different compression ratios, across in and out of domain, longer contexts, other scales and backbones, showing the effectiveness of adaptive allocation.
\end{itemize}

\section{Related Work}
\textbf{Context Compression.} A long context can be re-encoded into a compact representation that replaces its tokens for the decoder. The dominant recipe distills per-prompt compressed tokens~\citep{wingate2022cc} or appends compression tokens~\citep{mu2023gist,chevalier2023autocompressors}, including ICAE~\citep{ge2024icae}, 500xCompressor~\citep{li2024500x}, and enhanced position layouts~\citep{zhao2025epl}; SAC~\citep{liu2026sac} instead marks tokens of the context itself with a learned embedding and aggregates each chunk into their key--value states. Encoder-side systems cross-attend to externally encoded chunks~\citep{yen2024cepe} or project a retriever embedding into one input token~\citep{cheng2024xrag}, while hard-prompt methods delete tokens a small model deems uninformative~\citep{li2023selectivecontext,jiang2023llmlingua,pan2024llmlingua2}, corroborating varying compressibility but capping compression at whole-token granularity. Question-aware methods instead prune text using the query, including LongLLMLingua, Perception Compressor, and AttentionRAG~\citep{jiang2024longllmlingua,tang2025perception,fang2025attentionrag}; CPC scores sentences for a given question~\citep{liskavets2025cpc}, and RECOMP compresses retrieved documents into extractive or abstractive text~\citep{xu2024recomp}. GMSA improves learned soft-token compression through group merging and layer semantic alignment~\citep{tang2026gmsa}. In contrast, \manta{} combines query-independent compressed representations with content-driven per-chunk allocation over nested prefixes. Parts of the fixed-ratio commitment have been relaxed, though none into query-independent, content-driven adaptivity: Activation Beacon~\citep{zhang2025beacon} trains across chunk ratios so one model serves a discrete grid, yet ratios stay externally set and coupled with streaming decoding rather than standalone chunk caches; COMI~\citep{tang2026comi} does allocate unevenly within a context, yet scores its units against the query, so the resulting compressed representation is specific to that query rather than reusable across queries. A separate, orthogonal line, KV-cache eviction~\citep{zhang2023h2o,li2024snapkv,xiao2024streamingllm}, prunes the decoder's cache over the \emph{raw tokens} by attention statistics or positional heuristics, and applies on top of a compressed cache, so the two families compose rather than compete. Architecturally, all of these tie the size of a chunk's compressed representation to something outside the content it carries: a ratio frozen into the weights during training, a small predefined grid of ratios, or the query at hand. Hence an information-dense chunk gets no more room than a redundant one of the same length, and any ratio beyond the training-time grid costs another trained model. \manta{} removes this coupling in the architecture itself. Matryoshka tokens make every prefix of a chunk's compressed representation a valid key--value cache, so all compression ratios coexist within one set of weights, and the tolerance-conditioned Elastic Allocator sets the prefix length per chunk from the content alone, which keeps the compressed representation query-independent and reusable while turning the compression ratio into a continuous inference-time condition.

\textbf{Nested Representation Learning.} Matryoshka Representation Learning~\citep{kusupati2022matryoshka} supervises every nested prefix of embedding jointly, so one vector serves a spectrum of cost--accuracy trade-offs; the principle has since reached visual tokens~\citep{cai2025m3} and the feature dimension of the KV cache~\citep{lin2025matryoshkakv}. In all of these the operating point is set externally; none learns it from the content being represented. \manta{} brings nesting to a new scenario, the Matryoshka tokens that carry a compressed context, and is, to our knowledge, the first query-independent context compressor whose per-chunk compression ratio follows the content of the text and is tunable at inference through a continuous tolerance.

\section{Method}
\label{sec:method}

\subsection{Preliminaries and Motivation}
\label{sec:prelim}

\begin{figure}[t]
\vspace{5pt}
\centering
\includegraphics[width=\linewidth]{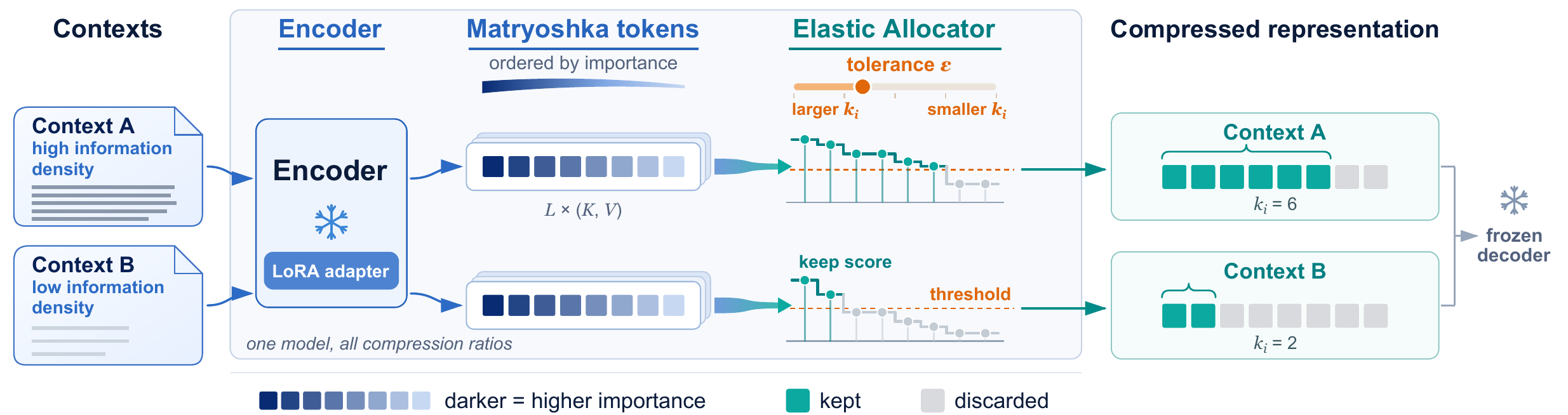}
\caption{Overview of \manta{}. A LoRA-adapted copy of the frozen backbone encodes each context into $m$ importance-ordered Matryoshka tokens, so every nested prefix $k$ is a valid compressed representation at ratio $C/k$. The Elastic Allocator reads $k$ off the content and the tolerance $\eps$.}
\label{fig:overview}
\vspace{0pt}
\end{figure}

\noindent \textbf{Preliminaries.} An input of $T$ tokens is split into $n$ fixed-length \emph{chunks} of $C$ tokens. A \emph{context compressor} replaces each chunk with at most $m$ \emph{Matryoshka tokens} (Fig.~\ref{fig:overview}), whose per-layer key--value states enter the decoder cache in place of the original tokens. Keeping $k_i$ tokens compresses chunk $i$ by $C/k_i$, and we call $k_i$ its \emph{allocation}. Uniform compression fixes the same $k$ for all chunks during training, whereas information-adaptive compression chooses $k_i$ for each chunk at inference. Let $\ell_i(k)$ denote the decoder LM loss when chunk $i$ retains $k$ tokens. We assume that $\ell_i(k)$ generally decreases with diminishing returns.
The selected-token compression path follows SAC~\citep{liu2026sac}: selected context positions are marked with a learned embedding and re-encoded bidirectionally into per-layer key--value states. Our contribution is to make these states prefix-nestable and to select each chunk's prefix length adaptively from its content and a shared tolerance.

\phantomsection\label{sec:motivation}\textbf{Motivation.} Uniform allocation would be optimal only if every chunk required the same allocation, and it does not: chunks differ widely in length-normalized surprisal, and erasing a chunk leaves the gold answer's loss essentially unchanged for most while a few carry the evidence, so one uniform $k$ must both over-provision and starve.

\subsection{Adaptive Allocation as Tolerance-Conditioned Sufficiency}
\label{sec:threshold}

We define the \emph{relative excess loss} $\delta_i(k)$ of chunk $i$ at allocation $k$, and the \emph{minimal sufficient allocation} as the smallest $k$ whose relative excess loss remains below a global tolerance $\eps$:
\begin{equation}
\delta_i(k) \;=\; \frac{\ell_i(k) - \ell_i^{\mathrm{ref}}}{\ell_i^{\mathrm{ref}}},
\qquad
k_i^\star(\eps) \;=\; \min\bigl\{\, k \in \{1,\dots,m\} \;:\; \delta_i(k) \;<\; \eps \,\bigr\}.
\label{eq:threshold}
\end{equation}
Here, $\ell_i^{\mathrm{ref}}=\ell_i(m)$ denotes the loss under the full allocation. This makes $\eps$ a dimensionless fractional tolerance and defines sufficiency relative to the full Matryoshka allocation rather than the uncompressed context. In particular, $\eps$ bounds the additional loss incurred when truncating from $m$ Matryoshka tokens to $k$. Notably, the decision is made independently for each chunk, while $\eps$ is shared globally. As a result, chunks with steeper curves receive larger $k$, whereas flatter curves receive smaller $k$. The total allocation $\sum_i k_i$ is not explicitly constrained and instead emerges from the shared $\eps$, which is calibrated to a target average ratio.

\subsection{Matryoshka Tokens}
\label{sec:matryoshka}

\textbf{Matryoshka Token Encoding.} Rather than appending dedicated compression tokens, we designate selected context tokens as Matryoshka tokens. We choose $m$ positions spaced one per $C/m$ tokens and mark them with a learned embedding $\ve_{\mathrm{mt}}$ added to their input embeddings. These tokens are re-encoded by an encoder, which is a LoRA-adapted~\citep{hu2022lora} copy of the frozen backbone with bidirectional attention. This allows each token to access the entire chunk. The compressed representation of chunk $i$ consists of their per-layer KV states over $L$ layers of width $d$:
\begin{equation}
\mathcal{M}_i \;=\; \bigl\{\, (\mK_i^{(l)},\, \mV_i^{(l)}) \in \mathbb{R}^{m \times d} \,\bigr\}_{l=1}^{L},
\qquad
\mathcal{M}_i[{:}k] \;=\; \bigl\{\, (\mK_i^{(l)}[{:}k],\, \mV_i^{(l)}[{:}k]) \,\bigr\}_{l=1}^{L}.
\label{eq:kv}
\end{equation}
The frozen decoder attends to any prefix $\mathcal{M}_i[{:}k]$ using standard causal attention, just as it attends to raw-token KV states. All tokens retain their original absolute position IDs. Changing $k_i$ therefore does not shift the rotary position embedding (RoPE) phase of any other token~\citep{su2021rope}.

\textbf{Nesting Objective.} To make every prefix a valid compressed representation, we optimize the LM loss jointly over a ladder of nested prefix sizes at each step:
\begin{equation}
\mathcal{L}_{\mathrm{Mat}} \;=\; \textstyle\sum_{k \in K_{\mathrm{set}}} w_k \cdot \mathcal{L}_{\mathrm{LM}}\bigl(\mathrm{decoder}\bigl(\{\mathcal{M}_i[{:}k]\}_{i=1}^{n}\bigr) \to \mathrm{target}\bigr).
\label{eq:matryoshka}
\end{equation}
Here, $K_{\mathrm{set}}$ is the Matryoshka ladder consisting of a fixed set of nested prefix sizes, and $w_k$ denotes endpoint-protective weights, which upweight the ladder's two ends, $k{=}1$ and $k{=}m$, so that the extreme operating points are not underfit. Training each prefix jointly encourages earlier positions to retain more important information. Untrained sizes $k \notin K_{\mathrm{set}}$ also interpolate smoothly, allowing the allocator to output any integer. Additional explanations are shown in App.~\ref{app:setup}.

\subsection{Elastic Allocator and Training}
\label{sec:allocator}

\textbf{Architecture.} The allocator maps each chunk's Matryoshka-token KV states together with the tolerance $\eps$ to an allocation $k_i$. For each Matryoshka token $s$, the K and V states from all layers are projected to low-dimensional representations, concatenated, and mapped to a hidden feature. An embedding of $\eps$ is then added to condition the allocation.
\begin{equation}
\vh_s \;=\; \mW_h \bigl[ \textstyle\bigoplus_{l=1}^{L} ( \mW^{K}_{l}\vk_s^{(l)} \oplus \mW^{V}_{l}\vv_s^{(l)} ) \bigr] \;+\; \mathrm{MLP}_{\eps}(\eps),
\qquad
\va_{1:m} \;=\; \mathrm{SelfAttn}(\vh_{1:m}).
\label{eq:allocfeat}
\end{equation}
A single self-attention layer models interactions among the chunk's $m$ Matryoshka tokens. A per-token head then predicts a keep probability, and the cumulative minimum enforces the monotone decisions required by nesting, since a Matryoshka token can be kept only if all earlier ones are:
\begin{equation}
p_s = \sigma(\vw^\top \va_s),
\qquad
q_s = \min_{t \le s} p_t,
\qquad
k_i \;=\; \max\bigl(1,\; \textstyle\#\{\, s : q_s > 0.5 \,\}\bigr).
\label{eq:cummin}
\end{equation}
The allocator is lightweight and requires no additional re-encoding. The decoder directly uses the first $k_i$ Matryoshka tokens from each chunk. Allocation is query-independent by design because the allocator observes only the chunk content and $\eps$, which keeps compressed representations reusable.

\textbf{Training with Dynamic Tolerance.} Training labels are provided by a per-chunk oracle that applies the criterion of Eq.~\ref{eq:threshold} over the ladder:
\begin{equation}
k_i^{\mathrm{oracle}}(\eps) \;=\; \min\bigl\{\, k \in K_{\mathrm{set}} \;:\; \hat{\delta}_i(k) \;<\; \eps \,\bigr\},
\qquad
\hat{\delta}_i(k) \;=\; \frac{\ell_i(k) - \ell_i^{\mathrm{ref}}}{\max\bigl(\ell_i^{\mathrm{ref}},\, 10^{-3}\bigr)},
\label{eq:oracle}
\end{equation}
where $\hat{\delta}_i$ is the relative excess loss $\delta_i$ of Eq.~\ref{eq:threshold} with its denominator floored at $10^{-3}$ for numerical stability, and the losses $\ell_i(k)$ are evaluated without gradients while all other chunks use the allocator's own predictions (App.~\ref{app:recipe}). Oracle labels are searched over the ladder $K_{\mathrm{set}}$, limiting the cost to $|K_{\mathrm{set}}|$ forwards per chunk. Since the head predicts a keep probability for each Matryoshka token, the resulting $k_i$ in Eq.~\ref{eq:cummin} can take any integer value in $\{1,\dots,m\}$. We train the head with per-token binary cross-entropy against $y_s = \mathbf{1}[s \le k_i^{\mathrm{oracle}}]$:
\begin{equation}
\mathcal{L}_{\mathrm{alloc}} \;=\; \textstyle -\frac{1}{m}\sum_{s=1}^{m} \bigl[\, y_s \log p_s + (1-y_s)\log(1-p_s) \,\bigr],
\qquad
\mathcal{L} \;=\; \mathcal{L}_{\mathrm{Mat}} + \alpha\, \mathcal{L}_{\mathrm{alloc}}.
\label{eq:total}
\end{equation}

We ramp $\alpha$ during training and detach the allocator inputs, so the head sends no gradient to the encoder and the compressed representation is shaped by the ladder objective alone. The key design is \textbf{dynamic $\eps$}. At each step, we sample $\eps$ from a grid and use it both to condition the allocator (Eq.~\ref{eq:allocfeat}) and to define the oracle target (Eq.~\ref{eq:oracle}). Under a single fixed $\eps$, the allocator would see one target per chunk and could ignore its $\eps$ input; sampling $\eps$ exposes it to the whole family of oracle allocations, so it learns how $k_i$ moves with the tolerance. This joint conditioning enables effective inference-time control through $\eps$. More analysis is shown in \S\ref{sec:knob}.

\phantomsection\label{sec:training}\textbf{Two-Stage Training.} We train the compression modules in two stages. Stage~1 pretrains them on a general-domain corpus with the ladder objective in Eq.~\ref{eq:matryoshka}; the allocator is held out at the beginning and ramped in over the later part of the stage, once the nested representation has formed. Stage~2 fine-tunes the same parameters on a question-answering mixture, with the allocator trained throughout. Only the encoder LoRA and the allocator are trainable. The decoder remains frozen, which keeps the compressed representations compatible with raw-token KV states. Further details are provided in App.~\ref{app:recipe}.

\FloatBarrier
\section{Experiments}
\label{sec:experiments}

\subsection{Experimental Setup}
\label{sec:setup}

\textbf{Dataset and Evaluation Metrics.} We pretrain on the long-form corpus PG-19~\citep{rae2020pg19}, and fine-tune and evaluate on the MRQA~\citep{fisch2019mrqa} question-answering benchmark, reporting both of its test splits, six in-domain (ID) and six out-of-domain (OOD) datasets. We additionally evaluate on needle-QA at 4K--32K tokens, far beyond the training length. MRQA metrics are SQuAD-normalized~\citep{rajpurkar2016squad} token-F1 and exact match (EM), macro-averaged within each split. The supplementary LongBench~\citep{bai2024longbench} diagnostic reports official task F1 on a percentage scale and its unweighted mean (App.~\ref{app:repro}).

\textbf{Implementation Details.} \manta{} uses Llama-3.2-1B~\citep{grattafiori2024llama3} as both encoder and decoder, with Llama-3.2-3B, Llama-3.1-8B and Qwen2.5-1.5B~\citep{yang2024qwen25} in the generalization studies. The encoder's LoRA~\citep{hu2022lora} adapters and the Elastic Allocator are trainable, and the decoder stays frozen. Each context is partitioned into chunks of $C{=}512$ tokens, each encoded into $m{=}32$ importance-ordered Matryoshka tokens of which the allocator retains a prefix of any length $k_i \in \{1,\dots,32\}$, trained over the ladder $K_{\mathrm{set}} = \{1,2,4,8,16,32\}$, so a single model covers $16\times$ to $512\times$. Both training stages resample the tolerance $\eps$ at every step. Complete hyperparameters are in App.~\ref{app:recipe}.

\textbf{Baselines.} We compare against three soft context compression methods, ICAE~\citep{ge2024icae}, 500xCompressor~\citep{li2024500x}, and SAC~\citep{liu2026sac}, each of which commits to one compression ratio during training and is therefore trained separately for every ratio. Also, we report the backbone fine-tuned on uncompressed contexts as an uncompressed reference. These MRQA baselines are retrained on the same data under the same protocol as \manta{} and scored by the identical scorer.

\subsection{Main Results}
\label{sec:main}\label{sec:multirate}

\begin{table}[t]
\vspace{0pt}
\caption{Main results at 64$\times$ compression on full MRQA. \manta{} uses one adaptive model at $\eps{=}0.05$, while baselines are trained per ratio.}
\label{tab:main}
\centering
\scriptsize
\setlength{\tabcolsep}{2.6pt}
\begin{subtable}{\linewidth}
\centering
\caption*{(a) MRQA in-domain}
\resizebox{\linewidth}{!}{
\begin{tabular}{cccccccccccccccc}
\toprule
\multicolumn{1}{c}{\multirow{2}{*}{\textbf{Methods}}} & \multirow{2}{*}{\textbf{Ratio}} & \multicolumn{2}{c}{\textbf{SQuAD}} & \multicolumn{2}{c}{\textbf{NewsQA}} & \multicolumn{2}{c}{\textbf{TriviaQA}} & \multicolumn{2}{c}{\textbf{SearchQA}} & \multicolumn{2}{c}{\textbf{HotpotQA}} & \multicolumn{2}{c}{\textbf{NQ}} & \multicolumn{2}{c}{\textbf{Average}} \\
\cmidrule(lr){3-4}\cmidrule(lr){5-6}\cmidrule(lr){7-8}\cmidrule(lr){9-10}\cmidrule(lr){11-12}\cmidrule(lr){13-14}\cmidrule(lr){15-16}
 & & F1 & EM & F1 & EM & F1 & EM & F1 & EM & F1 & EM & F1 & EM & F1 & EM \\
\midrule
Full-FT & 1$\times$ & 91.5 & 85.0 & 68.3 & 52.7 & 82.4 & 78.1 & 88.1 & 83.3 & 80.9 & 65.5 & 79.2 & 67.5 & 81.73 & 72.01 \\
\midrule
ICAE & 64$\times$ & 34.2 & 22.4 & 24.6 & 13.3 & 57.9 & 52.1 & 69.1 & 62.5 & 39.0 & 25.3 & 49.5 & 33.6 & 45.70 & 34.85 \\
500xC & 64$\times$ & 38.4 & 26.4 & 29.1 & 17.8 & 59.2 & 53.2 & 76.2 & 70.4 & 49.4 & 34.2 & 54.0 & 39.5 & 51.04 & 40.25 \\
SAC & 64$\times$ & 37.0 & 25.5 & 31.9 & 19.3 & 65.1 & 59.2 & \best{78.7} & \best{72.4} & 47.9 & 32.1 & 51.4 & 37.1 & 52.01 & 40.93 \\
\ours \textbf{\manta{}} & \textbf{65$\times$} & \best{46.5} & \best{33.5} & \best{35.8} & \best{22.1} & \best{65.2} & \best{59.3} & 78.1 & 72.0 & \best{57.5} & \best{41.0} & \best{58.0} & \best{43.1} & \best{56.87} & \best{45.17} \\
\bottomrule
\end{tabular}}
\end{subtable}

\vspace{5pt}
\begin{subtable}{\linewidth}
\centering
\caption*{(b) MRQA out-of-domain}
\resizebox{\linewidth}{!}{
\begin{tabular}{cccccccccccccccc}
\toprule
\multicolumn{1}{c}{\multirow{2}{*}{\textbf{Methods}}} & \multirow{2}{*}{\textbf{Ratio}} & \multicolumn{2}{c}{\textbf{BioASQ}} & \multicolumn{2}{c}{\textbf{DROP}} & \multicolumn{2}{c}{\textbf{DuoRC}} & \multicolumn{2}{c}{\textbf{RACE}} & \multicolumn{2}{c}{\textbf{RelExt}} & \multicolumn{2}{c}{\textbf{TbQA}} & \multicolumn{2}{c}{\textbf{Average}} \\
\cmidrule(lr){3-4}\cmidrule(lr){5-6}\cmidrule(lr){7-8}\cmidrule(lr){9-10}\cmidrule(lr){11-12}\cmidrule(lr){13-14}\cmidrule(lr){15-16}
 & & F1 & EM & F1 & EM & F1 & EM & F1 & EM & F1 & EM & F1 & EM & F1 & EM \\
\midrule
Full-FT & 1$\times$ & 75.4 & 62.9 & 53.8 & 44.8 & 65.3 & 55.8 & 51.5 & 39.5 & 86.5 & 75.6 & 67.0 & 58.7 & 66.59 & 56.21 \\
\midrule
ICAE & 64$\times$ & 46.3 & 35.7 & 31.1 & 22.5 & 16.7 & 11.6 & 19.5 & 12.0 & 65.4 & 52.9 & 26.5 & 20.0 & 34.26 & 25.78 \\
500xC & 64$\times$ & 46.4 & 38.8 & 32.3 & 24.9 & 16.3 & 11.0 & 20.9 & 11.6 & \best{71.3} & \best{59.2} & 34.9 & 28.2 & 37.02 & 28.94 \\
SAC & 64$\times$ & 54.0 & 43.2 & 35.7 & 26.9 & 27.6 & 21.2 & 23.1 & 13.2 & 55.5 & 42.8 & \best{44.8} & \best{36.3} & 40.10 & 30.59 \\
\ours \textbf{\manta{}} & \textbf{65$\times$} & \best{55.2} & \best{45.3} & \best{35.8} & \best{27.0} & \best{30.3} & \best{23.5} & \best{26.3} & \best{16.0} & 64.5 & 52.0 & 41.5 & 33.7 & \best{42.25} & \best{32.92} \\
\bottomrule
\end{tabular}}
\end{subtable}
\vspace{5pt}
\end{table}

\textbf{Overall Performance.} We first validate whether one adaptive model can outperform a family of compressors each trained for a single uniform ratio. Tab.~\ref{tab:main} reports the comparison at 64$\times$, with $\eps$ chosen so that \manta{}'s nominal ratio is strictly higher, ruling out any advantage from compressing less. \manta{} reaches 56.87 token-F1 in domain and 42.25 out of domain, ahead of the strongest baseline on either split, by 9.3\% and 5.4\% relative, and the same ordering holds in EM, so a single information-adaptive model beats every dedicated per-ratio compressor on both splits and metrics.

\begin{figure}[!tb]
\vspace{5pt}
\centering
\includegraphics[width=0.85\linewidth]{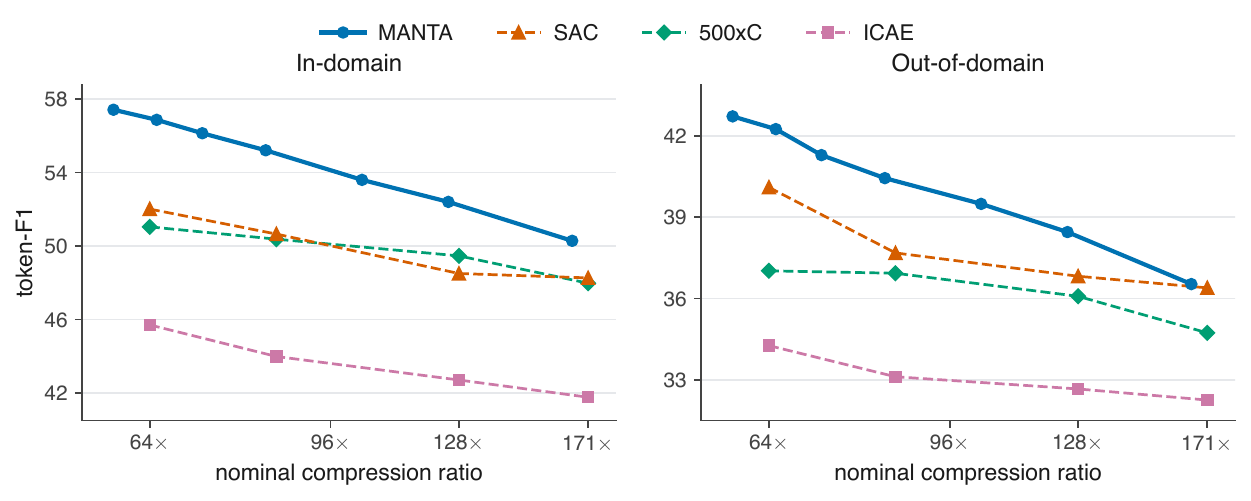}
\caption{Performance curves of different compression ratios. Token-F1 is plotted against compression ratio on ID and OOD data, comparing one \manta{} model with dedicated per-ratio baselines.}
\label{fig:pareto}
\vspace{0pt}
\end{figure}

\textbf{Higher Compression Ratios.} To show the performance at different compression ratios, we employ the same model at different tolerances against baselines retrained at the nearest lower ratio. Tab.~\ref{tab:multirate} shows that \manta{} obtains substantial gains at every compression ratio, on both splits and in both metrics. Specifically, at 91$\times$ it improves in-domain token-F1 by 7.9\% relative over the strongest baseline at 85$\times$, and it still clears the best 64$\times$ baseline by 5.1\% while compressing 1.42$\times$ harder. Fig.~\ref{fig:pareto} plots the resulting curve, in which one \manta{} model consistently outperforms the per-ratio family by changing the tolerance.
In App.~\ref{app:results}, we evaluate the same model truncated at uniform $k$ from 16$\times$ to 512$\times$, including untrained $k$ between the trained ladder points; performance varies smoothly and monotonically, confirming that every Matryoshka prefix is a usable compressed representation.

\begin{wraptable}{r}{0.5\textwidth}
\vspace{-12pt}
\refstepcounter{table}
{\normalfont\normalsize\raggedright
\noindent Table~\thetable: Main results at different compression ratios on MRQA.\par}

\label{tab:multirate}
\centering
\small
\tightrules
\setlength{\tabcolsep}{2pt}
\renewcommand{\arraystretch}{0.85}
\begin{tabularx}{\linewidth}{ccYYYY}
\toprule
\multirow{2}{*}{\textbf{Method}} & \multirow{2}{*}{\textbf{Ratio}} & \multicolumn{2}{c}{\textbf{ID}} & \multicolumn{2}{c}{\textbf{OOD}} \\
\cmidrule(lr){3-4}\cmidrule(lr){5-6}
 & & \hd{F1} & \hd{EM} & \hd{F1} & \hd{EM} \\
\midrule
Full-FT & 1$\times$ & 81.73 & 72.01 & 66.59 & 56.21 \\
\midrule
ICAE & 64$\times$ & 45.70 & 34.85 & 34.26 & 25.78 \\
500xC & 64$\times$ & 51.04 & 40.25 & 37.02 & 28.94 \\
SAC & 64$\times$ & 52.01 & 40.93 & 40.10 & 30.59 \\
\ours \textbf{\manta{}} & \textbf{65$\times$} & \best{56.87} & \best{45.17} & \best{42.25} & \best{32.92} \\
ICAE & 85$\times$ & 43.98 & 33.15 & 33.11 & 24.25 \\
500xC & 85$\times$ & 50.37 & 39.45 & 36.93 & 28.24 \\
SAC & 85$\times$ & 50.65 & 39.94 & 37.68 & 28.60 \\
\ours \textbf{\manta{}} & \textbf{91$\times$} & \best{54.65} & \best{43.45} & \best{39.94} & \best{30.73} \\
ICAE & 128$\times$ & 42.70 & 32.14 & 32.66 & 23.80 \\
500xC & 128$\times$ & 49.46 & 38.82 & 36.08 & 27.30 \\
SAC & 128$\times$ & 48.50 & 38.13 & 36.82 & 28.09 \\
\ours \textbf{\manta{}} & \textbf{134$\times$} & \best{51.92} & \best{41.16} & \best{37.73} & \best{29.17} \\
\bottomrule
\end{tabularx}\par
\vspace{12pt}
\refstepcounter{table}
{\normalfont\normalsize\raggedright
\noindent Table~\thetable: Long-context needle-QA in token-F1 with one \manta{} model at $\eps{=}0.05$.\par}
\label{tab:longctx}
\vspace{2pt}
\centering
\footnotesize
\tightrules
\setlength{\tabcolsep}{2.6pt}
\begin{tabularx}{\linewidth}{lYYYY}
\toprule
\textbf{Context} & \hd{4K} & \hd{8K} & \hd{16K} & \hd{32K} \\
\midrule
SAC (64$\times$) & 35.6 & 26.8 & 23.8 & 9.9 \\
\ours \textbf{\manta{} (65$\times$)} & \best{36.7} & \best{31.3} & \best{28.5} & \best{17.2} \\
\bottomrule
\end{tabularx}
\vspace{16pt}

\vspace{0pt}
\refstepcounter{table}
{\normalfont\normalsize\raggedright
\noindent Table~\thetable: Performance across model scales at 64$\times$ compression, evaluated by token-F1 on MRQA.\par}
\label{tab:scale}
\centering
\footnotesize
\tightrules
\setlength{\tabcolsep}{2.2pt}
\begin{tabularx}{\linewidth}{lYYYYYY}
\toprule
\multirow{2}{*}{\textbf{Method}} & \multicolumn{2}{c}{\textbf{1B}} & \multicolumn{2}{c}{\textbf{3B}} & \multicolumn{2}{c}{\textbf{8B}} \\
\cmidrule(lr){2-3}\cmidrule(lr){4-5}\cmidrule(lr){6-7}
 & \hd{ID} & \hd{OOD} & \hd{ID} & \hd{OOD} & \hd{ID} & \hd{OOD} \\
\midrule
Full-FT & 81.73 & 66.59 & 84.72 & 73.21 & 84.65 & 73.71 \\
SAC & 52.01 & 40.10 & 64.15 & 47.88 & 66.74 & 51.98 \\
\ours \textbf{\manta{}} & \best{56.87} & \best{42.25} & \best{69.33} & \best{56.20} & \best{72.18} & \best{60.32} \\
\bottomrule
\end{tabularx}
\vspace{0pt}
\end{wraptable}
\begingroup
\hyphenpenalty=2000
\emergencystretch=1.5em
\phantomsection\label{sec:deploy}\label{sec:longctx}
\textbf{Longer Contexts.} To examine generalization to longer contexts, we validate one model at a single tolerance on inputs several times longer than its training contexts. Tab.~\ref{tab:longctx} evaluates needle-QA from 4K to 32K tokens, over which \manta{} leads the dedicated 64$\times$ compressor at every length and by 18.3\% relative on average, with the margin widening as sparse filler grows. Tab.~\ref{tab:longbench} evaluates three LongBench tasks verified disjoint from MRQA by exact matching, where \manta{} leads SAC on all three tasks, lifting macro F1 from 16.06 to 20.82, a 29.6\% relative gain, while compressing harder at 68.14$\times$ against 63.97$\times$. This confirms transfer to longer natural documents without retraining.
\null\par
\phantomsection\label{sec:scale}
\textbf{Model Scales.} We repeat the 64$\times$ comparison at 1B, 3B and 8B in Tab.~\ref{tab:scale} to validate the scalability of the method. It can be concluded that \manta{} leads SAC at all three scales, by 8--9\% relative in domain throughout, while out of domain the margin grows sharply with scale, from 5.4\% at 1B to 16--17\% at 3B and 8B. Measured against each scale's own uncompressed reference, \manta{} recovers 70\% of in-domain token-F1 at 1B and 85\% at 8B, so a larger backbone gives up proportionally less to compression. Stronger backbones form richer nested compressed representations, allowing the allocator to separate dense and redundant chunks even more effectively at scale.
\par
\endgroup
\begin{table}[!b]
\vspace{0pt}
\caption{Question-disjoint LongBench performance on three natural long-document tasks using the Llama-3.1-8B backbone.}
\label{tab:longbench}
\centering
\small
\tightrules
\setlength{\tabcolsep}{6pt}
\begin{tabular}{lccccc}
\toprule
\hd{Method} & \hd{Actual context ratio} & \hd{Qasper} & \hd{2WikiMQA} & \hd{MuSiQue} & \hd{Macro F1} \\
\midrule
Full-FT & 1.00$\times$ & 43.26 & 36.99 & 22.99 & 34.41 \\
SAC & 63.97$\times$ & 23.45 & 10.48 & 14.24 & 16.06 \\
\ours \textbf{\manta{}} & \textbf{68.14$\times$} & \best{27.41} & \best{16.62} & \best{18.44} & \best{20.82} \\
\bottomrule
\end{tabular}
\vspace{0pt}
\end{table}
\WFclear
\newpage
\phantomsection\label{sec:backbone}
\setlength{\intextsep}{0pt}

\begin{wraptable}[10]{r}{0.5\textwidth}
\vspace{0pt}
\caption{Generalization across backbone families on Qwen2.5-1.5B.}
\label{tab:qwen}
\centering
\footnotesize
\tightrules
\setlength{\tabcolsep}{2.6pt}
\renewcommand{\arraystretch}{0.95}
\begin{tabularx}{\linewidth}{lYYYYY}
\toprule
\multirow{2}{*}{\textbf{Method}} &
\multirow{2}{*}{\textbf{Ratio}} &
\multicolumn{2}{c}{\textbf{ID}} &
\multicolumn{2}{c}{\textbf{OOD}} \\
\cmidrule(lr){3-4}\cmidrule(lr){5-6}
 & & \hd{F1} & \hd{EM} & \hd{F1} & \hd{EM} \\
\midrule
SAC & 64$\times$ & 48.56 & 37.67 & 38.86 & 29.57 \\
\ours \textbf{\manta{}} & 64$\times$ &
\best{51.42} & \best{39.83} & \best{40.73} & \best{31.40} \\
\addlinespace[3pt]
SAC & 128$\times$ & 44.64 & 34.47 & 35.55 & 27.12 \\
\ours \textbf{\manta{}} & 128$\times$ &
\best{46.91} & \best{36.28} & \best{38.31} & \best{29.59} \\
\bottomrule
\end{tabularx}
\vspace{5pt}
\end{wraptable}
\textbf{Different Backbone Families.} Tab.~\ref{tab:qwen} repeats the comparison on Qwen2.5-1.5B at matched compression ratio to verify that the method is not tied to one backbone family. It is shown that \manta{} leads at both compression ratios on both splits and in both metrics, by 5.9\% relative in domain at 64$\times$ and by 7.8\% out of domain at 128$\times$, the latter margin wider than the corresponding one on Llama-1B. This greatly demonstrates the generalization of the proposed information-adaptive context compression.
\WFclear

\FloatBarrier
\subsection{Ablation Studies}
\label{sec:ablations}

\begin{wraptable}{r}{0.5\textwidth}
\vspace{0pt}
\caption{Architecture ablation at 64$\times$ compression on full MRQA.}
\label{tab:ablation-arch}
\centering
\footnotesize
\tightrules
\setlength{\tabcolsep}{2.6pt}
\begin{tabularx}{\linewidth}{ccYYYY}
\toprule
\multicolumn{2}{c}{\textbf{Components}} & \multicolumn{2}{c}{\textbf{ID}} & \multicolumn{2}{c}{\textbf{OOD}} \\
\cmidrule(lr){1-2}\cmidrule(lr){3-4}\cmidrule(lr){5-6}
\hd{Matryoshka} & \hd{Allocator} & \hd{F1} & \hd{EM} & \hd{F1} & \hd{EM} \\
\midrule
\xmark & \xmark & 52.01 & 40.93 & 40.10 & 30.59 \\
\cmark & \xmark & 53.50 & 42.41 & 39.66 & 30.58 \\
\ours \cmark & \cmark & \best{56.87} & \best{45.17} & \best{42.25} & \best{32.92} \\
\bottomrule
\end{tabularx}
\vspace{5pt}
\end{wraptable}
\textbf{Component Ablation.} \manta{} adds two components to a compressive encoder, so Tab.~\ref{tab:ablation-arch} removes each in turn under one recipe. Specifically, without the allocator the model is pure uniform-$k$ Matryoshka. Nesting alone lifts in-domain token-F1 by 2.9\% relative but leaves the out-of-domain split essentially unchanged; restoring the allocator adds a further 6.3\% relative in domain and recovers the out-of-domain gain. Both components help in domain, but only the allocator moves the out-of-domain split.
\WFclear

\begin{wraptable}{r}{0.5\textwidth}
\vspace{0pt}
\caption{Adaptive vs.\ uniform allocation of the model, evaluated by token-F1 on full MRQA.}
\label{tab:ablation-adaptive}
\centering
\footnotesize
\tightrules
\setlength{\tabcolsep}{2pt}
\begin{tabular*}{\linewidth}{@{\extracolsep{\fill}}cccccc@{}}
\toprule
\multicolumn{2}{c}{\textbf{mean $k$}} & \multicolumn{2}{c}{\textbf{ID}} & \multicolumn{2}{c}{\textbf{OOD}} \\
\cmidrule(lr){1-2}\cmidrule(lr){3-4}\cmidrule(lr){5-6}
\hd{Unif.} & \hd{Adapt.} & \hd{Unif.} & \hd{Adapt.} & \hd{Unif.} & \hd{Adapt.} \\
\midrule
10 & 9.43 & 56.12 & \best{57.83} & 41.26 & \best{43.19} \\
8 & 7.84 & 55.04 & \best{56.87} & 40.31 & \best{42.25} \\
6 & 6.14 & 53.12 & \best{55.21} & 39.53 & \best{40.44} \\
\bottomrule
\end{tabular*}
\vspace{5pt}
\end{wraptable}
\textbf{Uniform vs.\ Adaptive Allocation.} We evaluate one model adaptively against its own uniform-$k$ prefixes to show the effectiveness of adaptive context compression. Each row of Tab.~\ref{tab:ablation-adaptive} pairs an adaptive operating point with a uniform truncation of the same model at a comparable mean allocation, so the two arms differ only in how the same nested representation is spent. Adaptive allocation wins on both splits in all three pairs. Concretely, a mean allocation of 7.84, itself below the uniform $k{=}8$ it is compared against, gains 3.3\% in domain and 4.8\% out of domain, and the top pair repeats this at 3.0\% and 4.7\% while again spending less than its uniform counterpart. Therefore, spending a given mean allocation unevenly beats spreading it uniformly without retraining models.
\WFclear

\phantomsection\label{sec:threearm}
\textbf{Influence of Different Allocation Policies.} We employ an Elastic Allocator to achieve minimal sufficient allocation in \manta{}. To figure out the influence of different allocation policies, we compare three policies under 64$\times$ compression in Tab.~\ref{tab:threearm}: no allocator (uniform $k{=}8$), a naive allocator applying the same head with a global top-$k$, and the $\eps$-conditioned Elastic Allocator. The results indicate that the naive head brings little improvement over no allocator, whereas conditioning it on the tolerance gains a further 4.2\% in domain and 3.8\% out of domain at a smaller mean allocation. The assignment of the Elastic Allocator also varies appreciably within a sample, with its standard deviation of $k$ being 3.3$\times$ the naive one. The gain therefore comes strictly from content-driven differentiated allocation, showing that the heterogeneity of \S\ref{sec:motivation} is not merely present but exploitable.

\vspace{8pt}
\begin{table}[H]
\vspace{0pt}
\caption{Allocation-policy ablation at 64$\times$ compression under one recipe: no allocator, a naive global top-$k$ head, and the $\eps$-conditioned Elastic Allocator.}
\label{tab:threearm}
\centering
\small
\tightrules
\setlength{\tabcolsep}{5pt}
\begin{tabular}{lcccccc}
\toprule
\multirow{2}{*}{\textbf{Policy}} & \multicolumn{2}{c}{\textbf{Allocation}} & \multicolumn{2}{c}{\textbf{ID}} & \multicolumn{2}{c}{\textbf{OOD}} \\
\cmidrule(lr){2-3}\cmidrule(lr){4-5}\cmidrule(lr){6-7}
 & \hd{mean $k$} & \hd{$k$ std} & \hd{F1} & \hd{EM} & \hd{F1} & \hd{EM} \\
\midrule
None & 8.00 & 0.00 & 53.50 & 42.41 & 39.66 & 30.58 \\
Naive & 7.87 & 0.72 & 54.60 & 43.30 & 40.70 & 31.51 \\
\ours \textbf{Elastic} & 7.84 & \best{2.41} & \best{56.87} & \best{45.17} & \best{42.25} & \best{32.92} \\
\bottomrule
\end{tabular}
\vspace{-5pt}
\end{table}

\newpage
\subsection{Further Analysis}
\label{sec:knob}

\begin{wrapfigure}[16]{r}{0.5\textwidth}
\vspace{5pt}
\centering
\includegraphics[width=\linewidth]{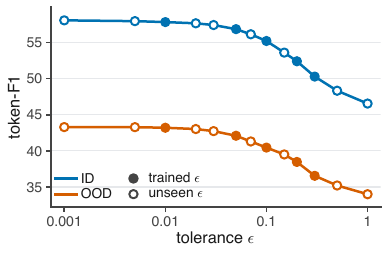}
\caption{The tolerance $\eps$ as a continuous control. Five solid points are trained and eight hollow points are unseen during training.}
\label{fig:knob}
\vspace{0pt}
\end{wrapfigure}

\textbf{Inference-Time Compression Control.} To test whether $\eps$ is a continuous control rather than a memorized grid, we evaluate 13 values on full MRQA, 8 of them off the 5-point training grid. Fig.~\ref{fig:knob} shows token-F1 declining smoothly as $\eps$ increases, while mean allocation falls monotonically across these values (Tab.~\ref{tab:knob}), spanning 52$\times$ to 342$\times$---a 6.6$\times$ widening over which token-F1 drops by only about 20\% relative on either split. Unseen tolerances fall on the trained curve, and $\eps{=}1.0$, three times the largest trained value, degrades gracefully. Since the $\eps$ scale is model-specific, hitting a target ratio takes one calibration pass on held-out data without a separate model per ratio (App.~\ref{app:results}).

\begin{figure}[H]
\vspace{0pt}
\centering
\includegraphics[width=\linewidth]{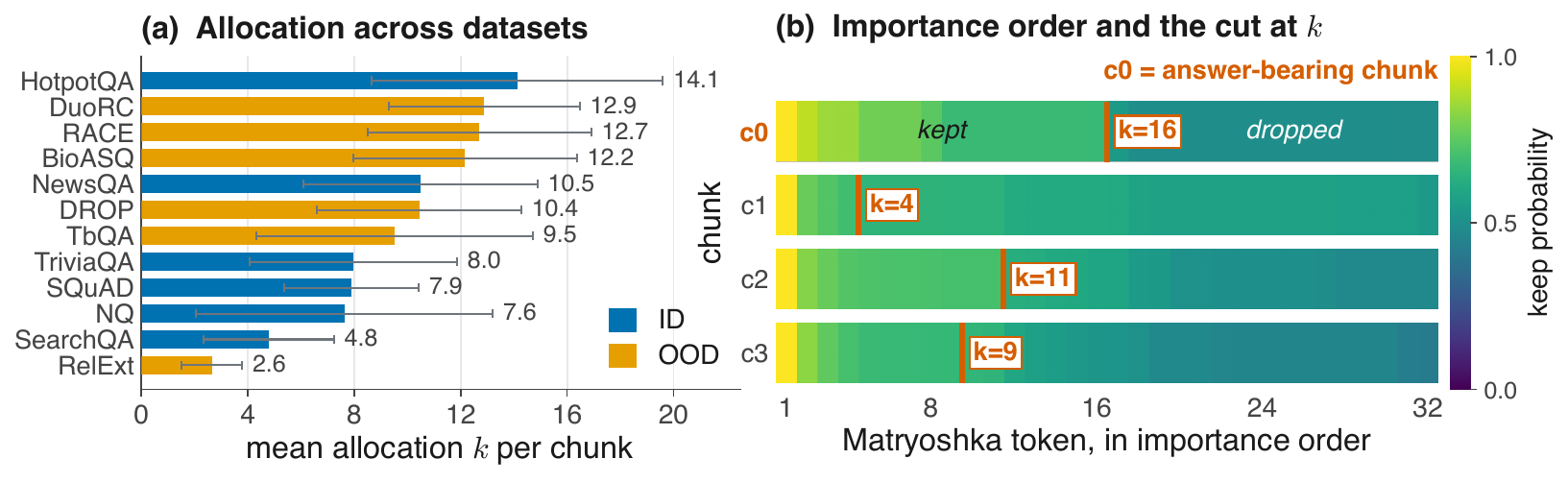}
\caption{Allocation behavior. (a) Mean and per-chunk spread of $k$ by dataset. (b) Four chunks of one NaturalQuestions document, their Matryoshka tokens in importance order and the cut at $k$.}
\label{fig:alloc}
\vspace{0pt}
\end{figure}

\textbf{Allocation Behavior.} To verify that a specific tolerance achieves adaptive allocation based on context, we fix $\eps{=}0.05$ and record every per-chunk $k$ on the full evaluation set. Fig.~\ref{fig:alloc}(a) aggregates them by dataset. It can be seen that per-dataset mean $k$ stretches several-fold, and allocations within one sample span almost the whole ladder, ordered by content difficulty rather than by the ID/OOD split. Fig.~\ref{fig:alloc}(b) also illustrates one NaturalQuestions document, its four chunks in Matryoshka-token importance order with the cut at $k$. It vividly indicates that the answer-bearing chunk receives four times the allocation of a distractor. These results show that one tolerance differentiates across corpora and within an input following the context, showing the utility of adaptive context compression.

\vspace{8pt}
\vspace{8pt}

\begin{wrapfigure}[12]{r}{0.5\textwidth}
\vspace{2pt}
\centering
\includegraphics[width=0.90\linewidth]{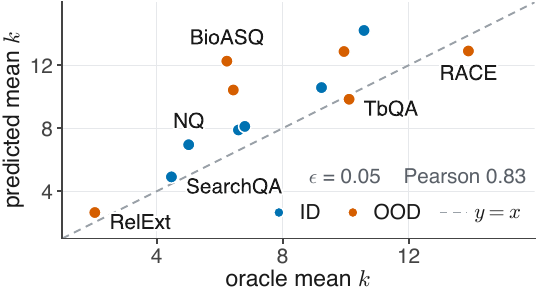}
\caption{Allocation fidelity at $\eps{=}0.05$ across ID and OOD datasets.}
\label{fig:calib}
\vspace{0pt}
\end{wrapfigure}

\textbf{Allocation Fidelity.} An allocator that only fit its training domains would be of little use, so we validate whether the head still reproduces the minimal sufficient allocation of Eq.~\ref{eq:oracle} off distribution, plotting per-dataset mean predicted $k$ against oracle $k$ on the evaluation set. The twelve datasets illustrated in Fig.~\ref{fig:calib} follow one calibration relation at Pearson 0.83, the six OOD ones interleaving with the six ID ones rather than forming a displaced cluster. Where the predictor results in a deviation, it leans toward retention. The head therefore learned the oracle criterion, not the training corpora. More comparison results are shown in Tab.~\ref{tab:fidelity}.

\newpage
\begin{wraptable}{r}{0.5\textwidth}
\vspace{0pt}
\caption{Redundancy of the retained Value states.}
\label{tab:mtok}
\centering
\footnotesize
\tightrules
\setlength{\tabcolsep}{2.6pt}
\begin{tabularx}{\linewidth}{lYYYY}
\toprule
\multirow{2}{*}{\textbf{Method}} & \multicolumn{2}{c}{\textbf{erank}$/k$ $\uparrow$} & \multicolumn{2}{c}{$\mathbf{|\cos|}$ $\downarrow$} \\
\cmidrule(lr){2-3}\cmidrule(lr){4-5}
 & \hd{64$\times$} & \hd{128$\times$} & \hd{64$\times$} & \hd{128$\times$} \\
\midrule
SAC & 0.839 & 0.869 & 0.553 & 0.614 \\
\ours \textbf{\manta{}} & \best{0.886} & \best{0.916} & \best{0.431} & \best{0.458} \\
\bottomrule
\end{tabularx}
\vspace{5pt}
\end{wraptable}

\textbf{Representation Analysis.} Differentiated allocation pays off only if the Matryoshka tokens kept carry distinct information, so we measure what nesting buys in the representation: the effective-rank ratio $\mathrm{erank}/k$ of the $k$ retained states and the mean pairwise $|\cos|$ between them on the Value cache, against SAC at matched compression (Tab.~\ref{tab:mtok}). Here $\mathrm{erank}$ is the exponential of the entropy of the normalized singular values of the $k$ retained states~\citep{roy2007erank}, so $\mathrm{erank}/k$ equals 1 only when they span $k$ equally weighted directions, and $|\cos|$ is the mean absolute cosine similarity over all pairs of them; higher $\mathrm{erank}/k$ and lower $|\cos|$ both mean less redundancy. \manta{}'s retained states are less redundant at both ratios, with a higher effective rank and a correlation lower by 22.1\% at 64$\times$, and the order is front-loaded, one leading Matryoshka token already approaching the answer likelihood of all 32. Nesting therefore yields an ordered, low-redundancy code under which prefix truncation degrades gracefully.

\section{Conclusion}
In this paper, we introduce \emph{information-adaptive context compression} to handle the problem of uniform context compression with fixed compression ratio. We formulate it as the \emph{minimal sufficient allocation}: the smallest allocation whose excess loss stays under one global tolerance. Specifically, we introduce \manta{} to realize it with (1) Matryoshka tokens, where any prefix length forms a valid compressed representation, and (2) a tolerance-conditioned Elastic Allocator that sets each chunk's allocation from content. Extensive experiments show that our method leads per-ratio baselines at different compression ratios, in and out of domain, on longer contexts, scales and backbones. Further analysis also verifies the effectiveness of adaptive allocation along information density.



\bibliography{iclr2027_conference}
\bibliographystyle{iclr2027_conference}

\appendix
\setlength{\intextsep}{12pt plus 2pt minus 2pt}
\newpage

\section{More Experimental Setup and Details}
\label{app:setup}

\subsection{More Training Details}
\label{app:recipe}

\begin{figure}[ht]
\centering
\includegraphics[width=0.9\linewidth]{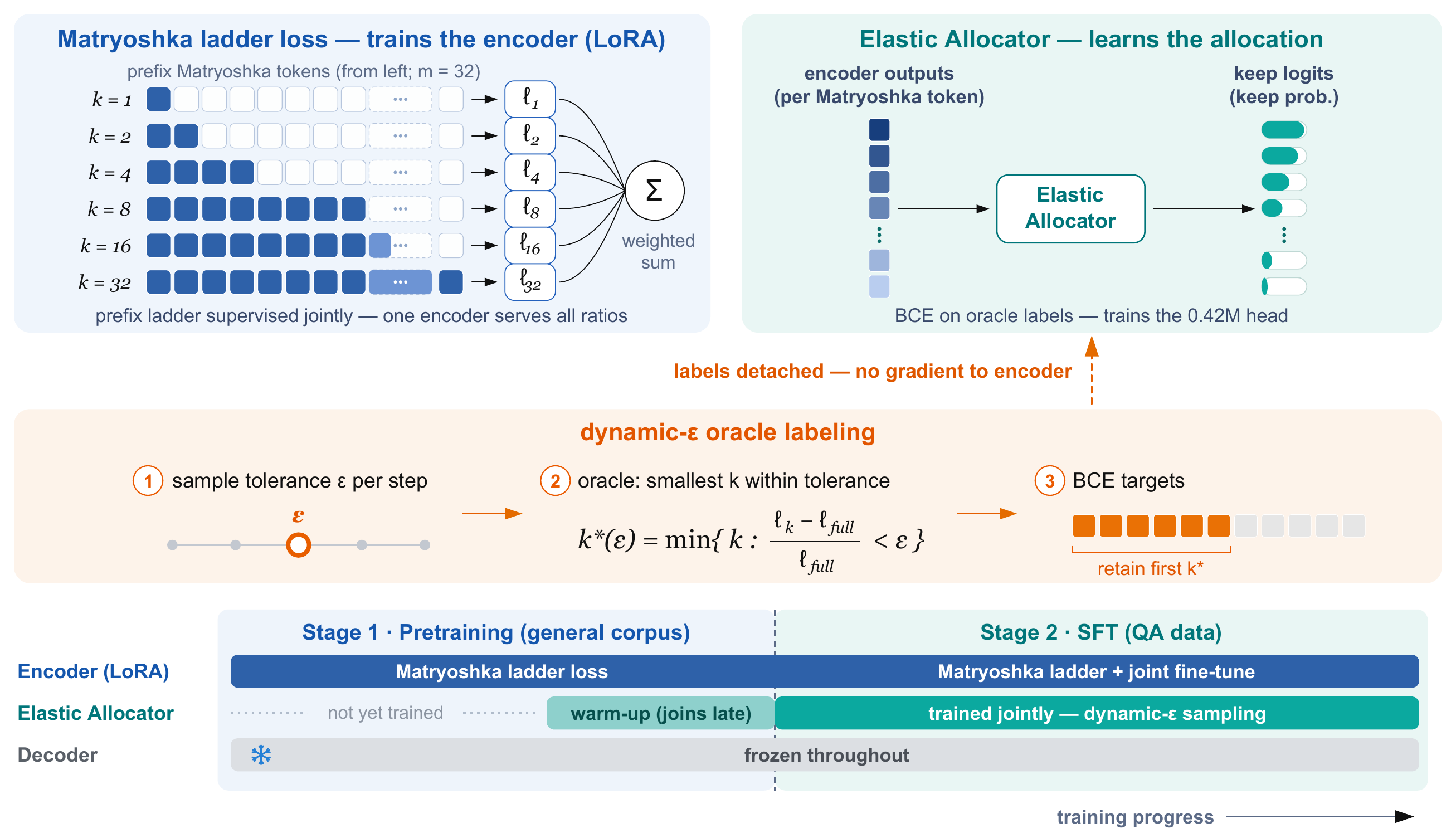}
\caption{Two-stage training. Stage 1 learns the Matryoshka tokens on general-domain text and ramps the allocator in over its later part, and Stage 2 jointly trains the encoder and allocator on QA data with dynamic $\eps$. The decoder remains frozen. In the top-left panel, the dashed cell abbreviates Matryoshka-token positions $9$--$31$.}
\label{fig:training}
\end{figure}

This section gives the settings behind the two-stage pipeline of \S\ref{sec:training}, sketched in Fig.~\ref{fig:training}.

\textbf{Stage 1 (pretraining)} learns the Matryoshka tokens on general-domain text: from scratch, we train 20{,}000 steps on PG-19~\citep{rae2020pg19} at batch 16 with learning rate $10^{-4}$ and 1{,}000 warmup steps, under the ladder objective of Eq.~\ref{eq:matryoshka} over $K_{\mathrm{set}} = \{1,2,4,8,16,32\}$, resampling the tolerance at every step from the grid $\{0.01, 0.05, 0.1, 0.2, 0.3\}$. The allocator is skipped for 7{,}000 steps, then ramped in over 5{,}000. 

\noindent \textbf{Stage 2 (SFT)} adapts encoder and allocator jointly to question answering: initialized from the Stage-1 adapter, it runs a further 20{,}000 steps on MRQA 320K at batch 16 with learning rate $5{\times}10^{-5}$ and 1{,}000 warmup steps, with the allocator at warmup skip 0 and ramp 3{,}000. 

\subsection{Evaluation Data and Protocol}
\label{app:repro}

\textbf{Data.} Full-MRQA is the complete MRQA evaluation pool of $n{=}67{,}854$ examples: 58{,}221 in domain from SearchQA, NaturalQuestions-Short, SQuAD, TriviaQA-web, HotpotQA, and NewsQA~\citep{dunn2017searchqa,kwiatkowski2019nq,rajpurkar2016squad,joshi2017triviaqa,yang2018hotpotqa,trischler2017newsqa}, and 9{,}633 out of domain from BioASQ, DROP, DuoRC.ParaphraseRC, RACE, RelationExtraction, and TextbookQA~\citep{tsatsaronis2015bioasq,dua2019drop,saha2018duorc,lai2017race,levy2017zeroshotre,kembhavi2017tqa}. The per-dataset sample counts behind Tab.~\ref{tab:main} are SQuAD 10{,}507, NewsQA 4{,}212, TriviaQA 7{,}785, SearchQA 16{,}980, HotpotQA 5{,}901, NQ 12{,}836, BioASQ 1{,}504, DROP 1{,}503, DuoRC 1{,}501, RACE 674, RelExt 2{,}948, and TextbookQA 1{,}503. Long-context evaluation uses needle-QA at 4K, 8K, 16K, and 32K with 500 samples each.

\textbf{Decoding and Scoring.} Every method encodes the context in chunks of $C{=}512$ and decodes greedily, generating at most 128 new tokens on MRQA and 64 on needle-QA. We score with SQuAD-normalized token-F1 and EM, taking the maximum over references, identically for every method in the paper. The Qwen experiments run on a Qwen-tokenized copy of the evaluation set.

\section{More Experimental Results}
\label{app:results}

\noindent \textbf{Complete Result Tables.}
This section gives the detailed results in the main paper, adding the metrics, ratios and tolerance points. They report the performance of the same models under the same protocol. Specifically, Tab.~\ref{tab:multirate-full} repeats the three operating points at $65\times$, $91\times$ and $134\times$ against the baselines retrained at the nearest lower ratio, and adds a fourth one at $180\times$, where the same model is queried at $\eps{=}0.34$ against baselines retrained at $171\times$. Tab.~\ref{tab:longctx-full} adds the metric of EM in addition to token-F1 at every context length over the same 500 long context needle-QA samples.

\begin{table}[ht]
\caption{Detailed results across four compression ratios on full MRQA in both token-F1 and EM, with baselines trained per ratio.}
\label{tab:multirate-full}
\centering
\small
\tightrules
\setlength{\tabcolsep}{7pt}
\begin{tabular}{lccccc}
\toprule
\multirow{2}{*}{\textbf{Method}} & \multirow{2}{*}{\textbf{Ratio}} & \multicolumn{2}{c}{\textbf{ID}} & \multicolumn{2}{c}{\textbf{OOD}} \\
\cmidrule(lr){3-4}\cmidrule(lr){5-6}
 & & \hd{F1} & \hd{EM} & \hd{F1} & \hd{EM} \\
\midrule
Full-FT & 1$\times$ & 81.73 & 72.01 & 66.59 & 56.21 \\
\midrule
ICAE & 64$\times$ & 45.70 & 34.85 & 34.26 & 25.78 \\
500xC & 64$\times$ & 51.04 & 40.25 & 37.02 & 28.94 \\
SAC & 64$\times$ & 52.01 & 40.93 & 40.10 & 30.59 \\
\ours \textbf{\manta{} ($\eps{=}0.05$)} & \textbf{65$\times$} & \best{56.87} & \best{45.17} & \best{42.25} & \best{32.92} \\
\midrule
ICAE & 85$\times$ & 43.98 & 33.15 & 33.11 & 24.25 \\
500xC & 85$\times$ & 50.37 & 39.45 & 36.93 & 28.24 \\
SAC & 85$\times$ & 50.65 & 39.94 & 37.68 & 28.60 \\
\ours \textbf{\manta{} ($\eps{=}0.12$)} & \textbf{91$\times$} & \best{54.65} & \best{43.45} & \best{39.94} & \best{30.73} \\
\midrule
ICAE & 128$\times$ & 42.70 & 32.14 & 32.66 & 23.80 \\
500xC & 128$\times$ & 49.46 & 38.82 & 36.08 & 27.30 \\
SAC & 128$\times$ & 48.50 & 38.13 & 36.82 & 28.09 \\
\ours \textbf{\manta{} ($\eps{=}0.22$)} & \textbf{134$\times$} & \best{51.92} & \best{41.16} & \best{37.73} & \best{29.17} \\
\midrule
ICAE & 171$\times$ & 41.76 & 30.79 & 32.25 & 22.98 \\
500xC & 171$\times$ & 47.97 & 37.52 & 34.73 & 26.12 \\
SAC & 171$\times$ & 48.26 & 37.93 & 36.39 & 27.70 \\
\ours \textbf{\manta{} ($\eps{=}0.34$)} & \textbf{180$\times$} & \best{49.75} & \best{39.36} & \best{36.42} & \best{27.94} \\
\bottomrule
\end{tabular}
\vspace{5pt}
\end{table}

\begin{table}[ht]
\caption{Detailed results on long-context needle-QA.}
\label{tab:longctx-full}
\centering
\small
\tightrules
\setlength{\tabcolsep}{5pt}
\begin{tabular}{lcccccccc}
\toprule
\multirow{2}{*}{\textbf{Method}} & \multicolumn{2}{c}{\textbf{4K}} & \multicolumn{2}{c}{\textbf{8K}} & \multicolumn{2}{c}{\textbf{16K}} & \multicolumn{2}{c}{\textbf{32K}} \\
\cmidrule(lr){2-3}\cmidrule(lr){4-5}\cmidrule(lr){6-7}\cmidrule(lr){8-9}
 & \hd{F1} & \hd{EM} & \hd{F1} & \hd{EM} & \hd{F1} & \hd{EM} & \hd{F1} & \hd{EM} \\
\midrule
SAC (64$\times$) & 35.6 & 28.6 & 26.8 & 21.6 & 23.8 & 19.6 & 9.9 & 6.6 \\
\ours \textbf{\manta{} (65$\times$)} & \best{36.7} & \best{30.6} & \best{31.3} & \best{25.4} & \best{28.5} & \best{23.6} & \best{17.2} & \best{13.0} \\
\bottomrule
\end{tabular}
\vspace{5pt}
\end{table}

\noindent \textbf{Influence of Uniform-$k$.}
One Matryoshka model is meant to serve every compression ratio by truncation alone, so whether quality degrades gracefully or collapses once the prefix is short remains unsolved. 
To this end, Tab.~\ref{tab:uniformk} truncates the same model to its first $k$ Matryoshka tokens at both the 6 trained points and 4 untrained intermediate ones, and evaluates each on full MRQA. It is shown that across the entire compression ratio from 512$\times$ at $k{=}1$ to 16$\times$ at $k{=}32$, in-domain token-F1 rises monotonically from 44.96 to 60.04, and OOD improves from 32.80 to 45.22. There is no collapse, indicating that every prefix is a usable operating point. Every untrained $k$ further lands between its two neighboring points on all four metrics, so the nested representation is continuous in between the trained ones, which licenses the arbitrary output length of the Elastic Allocator.

\begin{table}[ht]
\caption{Influence of uniform-$k$ compression. Every row is the same model truncated to its first $k$ Matryoshka tokens, evaluated on full MRQA. The 6 values of $k$ in the training ladder are marked, while the other 4 are unseen at training time.}
\label{tab:uniformk}
\centering
\small
\tightrules
\setlength{\tabcolsep}{7pt}
\begin{tabular}{@{}ccccccc@{}}
\toprule
\multirow{2}{*}{\textbf{$k$}} & \multirow{2}{*}{\makecell{\textbf{In training}\\\textbf{ladder}}} & \multirow{2}{*}{\textbf{Nominal ratio}} & \multicolumn{2}{c}{\textbf{Token-F1}} & \multicolumn{2}{c}{\textbf{EM}} \\
\cmidrule(lr){4-5}\cmidrule(lr){6-7}
 & & & \hd{ID} & \hd{OOD} & \hd{ID} & \hd{OOD} \\
\midrule
1 & \cmark & 512$\times$ & 44.96 & 32.80 & 35.00 & 24.90 \\
2 & \cmark & 256$\times$ & 47.57 & 35.49 & 37.31 & 27.21 \\
3 & & 171$\times$ & 49.34 & 37.44 & 38.80 & 28.92 \\
4 & \cmark & 128$\times$ & 50.79 & 38.27 & 40.04 & 29.83 \\
6 & & 85$\times$ & 53.12 & 39.53 & 42.06 & 30.70 \\
8 & \cmark & 64$\times$ & 55.04 & 40.31 & 43.74 & 31.17 \\
12 & & 43$\times$ & 57.20 & 42.21 & 45.48 & 32.67 \\
16 & \cmark & 32$\times$ & 58.34 & 43.59 & 46.42 & 34.10 \\
24 & & 21$\times$ & 59.59 & 44.59 & 47.50 & 34.88 \\
32 & \cmark & 16$\times$ & \best{60.04} & \best{45.22} & \best{47.89} & \best{35.32} \\
\bottomrule
\end{tabular}
\end{table}

\noindent \textbf{More Results on Different Tolerance Points.}
Tolerance offers a continuous control, yet only five values are seen in training, so Tab.~\ref{tab:knob} evaluates 13 of them, 8 unseen, to check that the performance generalizes well to unseen ones. Mean allocation drops monotonically from 9.80 to 1.50 Matryoshka tokens, widening the ratio 6.6$\times$ from 52$\times$ to 342$\times$, while in-domain token-F1 declines smoothly from 58.07 to 46.54, and the within-sample $k$ standard deviation falls from 3.04 to 0.12. This clearly validates the effectiveness that one \manta{} model not only performs well on trained ratio but also exhibits strong generalization ability to unseen compression ratio with diminished deviation.

\begin{table}[ht]
\caption{Results on more compression ratios. The 5 tolerances in the training grid are marked and set in bold, while the other 8 are unseen at training time.}
\label{tab:knob}
\centering
\small
\tightrules
\setlength{\tabcolsep}{6pt}
\begin{tabular}{cccccccc c}
\toprule
\multirow{2}{*}{\textbf{$\eps$}} & \multirow{2}{*}{\makecell{\textbf{In training}\\\textbf{grid}}} & \multirow{2}{*}{\textbf{Mean $k$}} & \multirow{2}{*}{\textbf{$\approx$Ratio}} & \multicolumn{2}{c}{\textbf{Token-F1}} & \multicolumn{2}{c}{\textbf{EM}} & \multirow{2}{*}{\makecell{\textbf{Within-sample}\\\textbf{$k$ std}}} \\
\cmidrule(lr){5-6}\cmidrule(lr){7-8}
 & & & & \hd{ID} & \hd{OOD} & \hd{ID} & \hd{OOD} & \\
\midrule
0.001 & & 9.80 & 52$\times$ & 58.07 & 43.28 & 46.22 & 33.82 & 3.04 \\
0.005 & & 9.63 & 53$\times$ & 57.96 & 43.27 & 46.09 & 33.79 & 3.00 \\
\textbf{0.01} & \cmark & \textbf{9.43} & \textbf{54$\times$} & \textbf{57.83} & \textbf{43.19} & \textbf{46.00} & \textbf{33.77} & \textbf{2.96} \\
0.02 & & 9.03 & 57$\times$ & 57.66 & 43.01 & 45.85 & 33.60 & 2.84 \\
0.03 & & 8.62 & 59$\times$ & 57.42 & 42.72 & 45.67 & 33.28 & 2.71 \\
\textbf{0.05} & \cmark & \textbf{7.84} & \textbf{65$\times$} & \textbf{56.87} & \textbf{42.25} & \textbf{45.17} & \textbf{32.92} & \textbf{2.41} \\
0.07 & & 7.10 & 72$\times$ & 56.14 & 41.29 & 44.65 & 31.98 & 2.08 \\
\textbf{0.1} & \cmark & \textbf{6.14} & \textbf{83$\times$} & \textbf{55.21} & \textbf{40.44} & \textbf{43.89} & \textbf{31.19} & \textbf{1.69} \\
0.15 & & 4.96 & 103$\times$ & 53.60 & 39.49 & 42.53 & 30.53 & 1.19 \\
\textbf{0.2} & \cmark & \textbf{4.09} & \textbf{125$\times$} & \textbf{52.40} & \textbf{38.45} & \textbf{41.56} & \textbf{29.83} & \textbf{0.89} \\
\textbf{0.3} & \cmark & \textbf{3.10} & \textbf{165$\times$} & \textbf{50.28} & \textbf{36.53} & \textbf{39.82} & \textbf{28.20} & \textbf{0.57} \\
0.5 & & 2.19 & 234$\times$ & 48.32 & 35.19 & 37.99 & 26.96 & 0.31 \\
1.0 & & 1.50 & 342$\times$ & 46.54 & 33.98 & 36.31 & 25.93 & 0.12 \\
\bottomrule
\end{tabular}
\end{table}

\noindent \textbf{Actual Allocation.}
To compare allocation efficiency with baseline methods, we evaluate actual retained compressed tokens and full-MRQA performance on both splits. Tab.~\ref{tab:app-allocation} shows that \manta{} retains fewer compressed tokens than SAC or ICAE while achieving the highest scores. This indicates that its gains come from representing retained information more effectively rather than simply retaining more compressed states.

\begin{table}[ht]
\caption{Actual allocation and full-MRQA performance for \manta{} and the two baselines.}
\label{tab:app-allocation}
\centering
\small
\tightrules
\setlength{\tabcolsep}{5pt}
\begin{tabular}{lcccccc}
\toprule
\multirow{2}{*}{\textbf{Method}} & \multirow{2}{*}{\textbf{Mean retained compressed tokens}} & \multirow{2}{*}{\textbf{Actual ratio}} & \multicolumn{2}{c}{\textbf{ID}} & \multicolumn{2}{c}{\textbf{OOD}} \\
\cmidrule(lr){4-5}\cmidrule(lr){6-7}
 & & & \hd{F1} & \hd{EM} & \hd{F1} & \hd{EM} \\
\midrule
ICAE & 12.76 & 43.18$\times$ & 45.70 & 34.85 & 34.26 & 25.78 \\
SAC & 12.76 & 43.18$\times$ & 52.01 & 40.93 & 40.10 & 30.59 \\
\ours \textbf{\manta{}} & 11.84 & 46.53$\times$ & \best{55.04} & \best{43.74} & \best{40.31} & \best{31.17} \\
\bottomrule
\end{tabular}
\end{table}

\noindent \textbf{Long-Context Generalization.}
We evaluate generalization on question-disjoint natural long documents using three LongBench tasks in Tab.~\ref{tab:app-longbench}. \manta{} leads Perception Compressor on all three tasks and raises macro F1 from 11.98 to 20.82, a 73.8\% relative gain, while compressing harder at 68.14$\times$ compared to 59.08$\times$. This supports the view that the method's advantage extends beyond the MRQA setting.

\begin{table}[H]
\vspace{0pt}
\caption{Question-disjoint LongBench comparison against Perception Compressor on three natural long-document tasks using the Llama-3.1-8B backbone.}
\label{tab:app-longbench}
\centering
\small
\tightrules
\setlength{\tabcolsep}{6pt}
\begin{tabular}{lccccc}
\toprule
\textbf{Method} & \textbf{Actual context ratio} & \textbf{Qasper} & \textbf{2WikiMQA} & \textbf{MuSiQue} & \textbf{Macro F1} \\
\midrule
Full-FT & 1.00$\times$ & 43.26 & 36.99 & 22.99 & 34.41 \\
Perception Compressor & 59.08$\times$ & 6.98 & 15.71 & 13.24 & 11.98 \\
\ours \textbf{\manta{}} & \textbf{68.14$\times$} & \best{27.41} & \best{16.62} & \best{18.44} & \best{20.82} \\
\bottomrule
\end{tabular}
\vspace{5pt}
\end{table}

\noindent \textbf{End-to-End Inference Cost.}
We compare end-to-end inference cost for dense and compressed methods across their evaluated operating points in Tab.~\ref{tab:app-efficiency}. \manta{} uses the least KV memory among the compressed methods at 0.103--0.226\,MB, while keeping decode throughput at 86.81--123.94 output/s with an allocation overhead of 3.12--4.18\,ms. This shows that adaptive allocation preserves the serving benefit rather than trading it away for accuracy.

\begin{table}[H]
\vspace{0pt}
\caption{End-to-end inference cost for dense and compressed methods at their evaluated operating points.}
\label{tab:app-efficiency}
\centering
\footnotesize
\tightrules
\setlength{\tabcolsep}{4pt}
\begin{tabular}{lcccccc}
\toprule
\textbf{Method} & \textbf{Ratio} & \textbf{Encode (ms)} & \textbf{Allocation (ms)} & \textbf{Decode (output/s)} & \textbf{KV (MB)} & \textbf{Peak (GB)} \\
\midrule
Full-FT & 1$\times$ & 29.32 & 0.00 & 88.97 & 17.26 & 5.41 \\
\midrule
ICAE & 64$\times$ & 34.41 & 0.00 & 61.22 & 1.201 & 3.36 \\
SAC & 64$\times$ & 29.14 & 0.00 & 87.95 & 0.278 & 5.36 \\
\ours \textbf{\manta{}} & 65$\times$ & 26.38 & 4.18 & 86.81 & \best{0.226} & 5.37 \\
\midrule
ICAE & 85$\times$ & 27.66 & 0.00 & 73.90 & 0.373 & 2.64 \\
SAC & 85$\times$ & 26.35 & 0.00 & 126.69 & 0.214 & 5.17 \\
\ours \textbf{\manta{}} & 91$\times$ & 26.80 & 3.12 & 122.52 & \best{0.153} & 5.17 \\
\midrule
ICAE & 128$\times$ & 27.26 & 0.00 & 73.02 & 0.260 & 2.64 \\
SAC & 128$\times$ & 26.56 & 0.00 & 124.62 & 0.151 & 5.17 \\
\ours \textbf{\manta{}} & 134$\times$ & 26.94 & 3.12 & 123.94 & \best{0.103} & 5.17 \\
\bottomrule
\end{tabular}
\vspace{5pt}
\end{table}
\noindent \textbf{Lower-Ratio Operating Curve.}
We evaluate the lower-ratio operating curve by comparing \manta{} with SAC at three operating points in Tab.~\ref{tab:app-operating}. Across 6.77$\times$--16.54$\times$ against SAC's 4$\times$--16$\times$, \manta{} remains ahead at all three points despite its higher realized compression, improving ID F1 by +0.45 to +4.50 and OOD F1 by +0.86 to +2.98 with a single nested checkpoint. This shows that the advantage is not limited to a single high-compression operating point.

\begin{table}[H]
\vspace{0pt}
\caption{Lower-ratio operating curve reported as the difference between \manta{} and SAC.}
\label{tab:app-operating}
\centering
\small
\tightrules
\setlength{\tabcolsep}{7pt}
\begin{tabular}{cccccc}
\toprule
\multirow{2}{*}{\textbf{\manta{} ratio}} & \multirow{2}{*}{\textbf{SAC ratio}} & \multicolumn{2}{c}{\textbf{ID}} & \multicolumn{2}{c}{\textbf{OOD}} \\
\cmidrule(lr){3-4}\cmidrule(lr){5-6}
 & & \hd{$\Delta$F1} & \hd{$\Delta$EM} & \hd{$\Delta$F1} & \hd{$\Delta$EM} \\
\midrule
6.77$\times$ & 4$\times$ & +0.45 & +0.01 & +0.86 & +0.17 \\
10.30$\times$ & 8$\times$ & +3.68 & +4.32 & +2.98 & +2.46 \\
16.54$\times$ & 16$\times$ & +4.50 & +4.98 & +2.70 & +2.77 \\
\bottomrule
\end{tabular}
\vspace{5pt}
\end{table}
\noindent \textbf{Training-Seed Stability.}
We evaluate performance across three independently trained seeds in Tab.~\ref{tab:app-seeds}. Mean performance reaches 70.0 $\pm$ 1.0 ID F1, 58.4 $\pm$ 1.2 ID EM, 57.5 $\pm$ 1.8 OOD F1, and 46.5 $\pm$ 2.1 OOD EM, showing strong results with limited variation across runs. This consistency supports the conclusion that the observed gains are not tied to one particular training run.

\begin{table}[H]
\vspace{0pt}
\caption{Performance stability across independently trained seeds.}
\label{tab:app-seeds}
\centering
\small
\tightrules
\setlength{\tabcolsep}{7pt}
\begin{tabular}{ccccc}
\toprule
\textbf{Training run} & \textbf{ID F1} & \textbf{ID EM} & \textbf{OOD F1} & \textbf{OOD EM} \\
\midrule
Run 1 & 70.1 & 58.9 & 55.9 & 44.2 \\
Run 2 & 68.9 & 57.1 & 57.3 & 46.7 \\
Run 3 & 70.9 & 59.3 & 59.4 & 48.5 \\
\midrule
\textbf{Mean $\pm$ sample SD} & \textbf{70.0 $\pm$ 1.0} & \textbf{58.4 $\pm$ 1.2} & \textbf{57.5 $\pm$ 1.8} & \textbf{46.5 $\pm$ 2.1} \\
\bottomrule
\end{tabular}
\vspace{5pt}
\end{table}
\FloatBarrier

\section{Further Analysis of Allocation and Representation}
\label{app:analysis}
\noindent \textbf{Context-Only Allocation and Reuse.}
We test whether a context-only Elastic Allocator can reuse one compressed representation across multiple questions in Tab.~\ref{tab:app-reuse}. \manta{} remains strongest on both splits, lifting ID F1 from 43.69 to 50.22 for a 14.9\% relative gain over SAC while improving OOD F1 from 40.01 to 40.36 and OOD EM from 29.95 to 31.38, and a fixed-background control gives the same qualitative conclusion. This supports query-independent deployment of the compressed representation.

\begin{table}[ht]
\vspace{0pt}
\caption{Multi-question reuse under a context-only Elastic Allocator.}
\label{tab:app-reuse}
\centering
\small
\tightrules
\setlength{\tabcolsep}{6pt}
\begin{tabular}{lcccc}
\toprule
\textbf{Method} & \textbf{ID F1} & \textbf{ID EM} & \textbf{OOD F1} & \textbf{OOD EM} \\
\midrule
ICAE & 34.82 & 22.33 & 31.80 & 22.81 \\
SAC & 43.69 & 30.81 & 40.01 & 29.95 \\
\ours \textbf{\manta{}} & \best{50.22} & \best{37.17} & \best{40.36} & \best{31.38} \\
\bottomrule
\end{tabular}
\vspace{5pt}
\end{table}

\noindent \textbf{Prefix-Loss Trend.}
We examine how reconstruction loss changes as progressively longer prefixes are retained in Tab.~\ref{tab:app-monotonicity}. Across all evaluation examples, the loss is predominantly non-increasing, reaching an overall monotonic-trend score of 67.6\%, with 67.2\% on the ID split and 70.0\% on the OOD split. This supports using nested prefixes as progressively richer compressed representations.

\begin{table}[ht]
\vspace{0pt}
\caption{Prefix-loss trend across the full MRQA evaluation pool.}
\label{tab:app-monotonicity}
\centering
\small
\tightrules
\setlength{\tabcolsep}{9pt}
\begin{tabular}{lcc}
\toprule
\textbf{Range} & \textbf{Examples} & \textbf{Monotonic-trend score} \\
\midrule
Overall & 67{,}854 & 67.6\% \\
ID & 58{,}221 & 67.2\% \\
OOD & 9{,}633 & 70.0\% \\
\bottomrule
\end{tabular}
\vspace{5pt}
\end{table}

\noindent \textbf{Elastic Allocator Cross-Domain Fidelity.}
Tab.~\ref{tab:fidelity} further aggregates the allocator's fidelity over the six ID and the six OOD datasets at different tolerances. On the full evaluation set we recompute the oracle $k$ of Eq.~\ref{eq:oracle} for every chunk in the same forward pass and compare it against the predicted $k$. Because the decoder loss is predominantly non-increasing in $k$ but may contain local reversals, we use $k_{\mathrm{pred}} \ge k_{\mathrm{oracle}}$ as a directional satisfaction criterion rather than an exact equivalence. The comparison therefore reports both the allocation error and its direction. 

\begin{table}[ht]
\vspace{0pt}
\caption{Detailed allocation fidelity at different tolerances. Predicted and oracle $k$ are compared per dataset, where ``satisfied'' denotes $\Pr[k_{\mathrm{pred}} \ge k_{\mathrm{oracle}}]$.}
\label{tab:fidelity}
\centering
\small
\tightrules
\setlength{\tabcolsep}{8pt}
\begin{tabular}{@{}ccccccc@{}}
\toprule
\multirow{2}{*}{\textbf{$\eps$}} & \multicolumn{2}{c}{\textbf{Pearson $r$}} & \multicolumn{2}{c}{\textbf{Mean abs.\ error}} & \multicolumn{2}{c}{\textbf{Satisfied}} \\
\cmidrule(lr){2-3}\cmidrule(lr){4-5}\cmidrule(lr){6-7}
 & \hd{ID} & \hd{OOD} & \hd{ID} & \hd{OOD} & \hd{ID} & \hd{OOD} \\
\midrule
0.01 & 0.96 & 0.88 & 1.32 & 1.94 & 72.7\% & 70.8\% \\
0.05 & 0.97 & 0.77 & 1.66 & 2.47 & 80.9\% & 77.3\% \\
0.10 & 0.92 & 0.69 & 1.23 & 2.27 & 83.1\% & 78.6\% \\
\bottomrule
\end{tabular}
\vspace{5pt}
\end{table}

It can be concluded that: (1) predicted and oracle allocations align closely on the trained domains, at Pearson 0.92--0.97 and a mean absolute error of 1.2--1.7, and the untrained domains cost a further 0.6--1.0 error and 2--5\% of constraint satisfaction rather than breaking the relation. (2) Correlation is the more tolerance-sensitive: it weakens on the OOD split as $\eps$ grows, because a larger tolerance compresses the oracle allocations into a narrow low range, shrinking the within-sample $k$ spread of Tab.~\ref{tab:knob} by 43\% from $\eps{=}0.01$ to $\eps{=}0.1$. This leaves less variation for correlation to track, while the absolute error over the same span does not grow. (3) Moreover, the error is also directional: 71--83\% of chunks receive at least their oracle allocation, and that share rises with $\eps$. This indicates that the head leans toward retention precisely where compression is most aggressive, which is the safe direction to miss in when a chunk's requirement is uncertain.

\noindent \textbf{Redundancy of Retained Matryoshka Tokens.}
To validate the redundancy, we compute each chunk's effective-rank ratio $\mathrm{erank}/k$ over its $k$ retained states from the spectral entropy~\citep{roy2007erank}, where higher means less redundant, and the mean pairwise $|\cos|$ between its retained Matryoshka tokens, where lower means less redundant, comparing SAC's own compressed tokens against \manta{}'s Matryoshka tokens at uniform $k$ and matched counts. Tab.~\ref{tab:redundancy} provides detailed results with a cross-chunk global variant of the effective rank. Across 64$\times$--128$\times$, \manta{} raises per-chunk $\mathrm{erank}/k$ by 5.4--6.4\%, cuts mean pairwise $|\cos|$ by 22.1--26.5\%, and lifts global effective rank by 1.7--2.7\% over SAC, showing that its higher fidelity at equal allocation stems from lower redundancy among retained Matryoshka tokens.

\begin{table}[ht]
\vspace{0pt}
\caption{Matryoshka-token redundancy compared at matched compression ratio.}
\label{tab:redundancy}
\centering
\small
\tightrules
\setlength{\tabcolsep}{7pt}
\begin{tabular}{lcccc}
\toprule
\textbf{Method} & \textbf{Ratio} & \textbf{erank$/k$ (V) $\uparrow$} & \textbf{$|\cos|$ (V) $\downarrow$} & \textbf{global erank (V) $\uparrow$} \\
\midrule
SAC & 64$\times$ & 0.839 & 0.553 & 0.848 \\
\ours \textbf{\manta{}} & 64$\times$ & \best{0.886} & \best{0.431} & \best{0.870} \\
\addlinespace[3pt]
SAC & 85$\times$ & 0.845 & 0.596 & 0.859 \\
\ours \textbf{\manta{}} & 85$\times$ & \best{0.899} & \best{0.438} & \best{0.882} \\
\addlinespace[3pt]
SAC & 128$\times$ & 0.869 & 0.614 & 0.881 \\
\ours \textbf{\manta{}} & 128$\times$ & \best{0.916} & \best{0.458} & \best{0.896} \\
\bottomrule
\end{tabular}
\vspace{5pt}
\end{table}

\noindent \textbf{Ordered Residual Coding.}
Redundancy is an unordered, symmetric property and whether the Matryoshka tokens form a meaningful sequence remained underexplored. Therefore, we push teacher-forced gold answers through the deployment compression path and measure answer-NLL under subsets of Matryoshka tokens, setting the learned canonical prefix order against reverse, shuffled and random-subset controls over 300 samples. Tab.~\ref{tab:residual} reports the results of different prefix lengths.

\begin{table}[ht]
\vspace{0pt}
\caption{Influence of Matryoshka-token order. Answer-NLL is computed over 300 samples, where lower is better.}
\label{tab:residual}
\centering
\small
\tightrules
\setlength{\tabcolsep}{9pt}
\begin{tabular}{lcccccc}
\toprule
\textbf{Matryoshka tokens $k$} & \textbf{1} & \textbf{2} & \textbf{4} & \textbf{8} & \textbf{16} & \textbf{32} \\
\midrule
Reverse & 5.03 & 4.25 & 3.70 & 3.25 & 2.79 & 1.01 \\
Shuffled & 4.42 & 3.89 & 3.20 & 2.54 & 1.72 & 1.02 \\
Random subset & 4.50 & 3.88 & 3.19 & 2.42 & 1.68 & 1.01 \\
\ours \textbf{Canonical (learned order)} & \best{1.33} & \best{1.26} & \best{1.22} & \best{1.14} & \best{1.08} & 1.01 \\
\bottomrule
\end{tabular}
\vspace{5pt}
\end{table}

The canonical order behaves like a residual code, meaning it possesses considerable efficiency starting from the first element. Specifically, one canonical Matryoshka token already reaches an answer-NLL of 1.33, close to the 1.01 of the full 32, and tightens gently to 1.08 at $k{=}16$. By contrast, the same Matryoshka tokens in any other arrangement start at 5.03 reversed, 4.42 shuffled and 4.50 as a random subset, and none reaches 1.33 until all 32 are kept. Moreover, marginal gains are correspondingly front-loaded, large for the first Matryoshka token and near zero afterwards. This strongly shows that the order and not the set carries the structure. 

\end{document}